# Conceptual Design and Mathematical Modelling of a Novel 2-DOF Electromagnetic Actuator with Linear I/O Relationship

Hai Nhan Le[a], Huy Truong Nguyen[b], Trung Thanh Nguyen[c] and Minh Tuan Pham[d,e]*

*[a]School of Mechanical & Mining Engineering, The University of Queensland (UQ), Brisbane, Australia; [b]Nuclear Engineering Department, Hydro Inc., Chicago, USA; [c]Computer-Aided Engineering Department, TechnoStar Co. Ltd, Tokyo, Japan; [d]Department of Machine Design, Faculty of Mechanical Engineering, Ho Chi Minh City University of Technology (HCMUT), Ho Chi Minh City, Vietnam; [e]Vietnam National University Ho Chi Minh City (VNU-HCM), Ho Chi Minh City, Vietnam*

First author: Hai Nhan Le, School of Mechanical & Mining Engineering, University of Queensland (UQ), St Lucia, Queensland, Australia. ORCID: https://orcid.org/0009-0009-4792-4028. E-mail: hainhan.le@uq.edu.au

Second author: Huy Truong Nguyen, Nuclear Engineering Department, Hydro Inc., Chicago, Illinois, USA. ORCID: https://orcid.org/0009-0002-0915-4017. E-mail: huytruong191199@gmail.com

Third author: Trung Thanh Nguyen, Computer-Aided Engineering Department, TechnoStar Co. Ltd, Tokyo, Japan. ORCID: https://orcid.org/0009-0002-5839-1991. E-mail: trungthanh@e-technostar.com

*Corresponding author: Minh Tuan Pham, Department of Machine Design, Faculty of Mechanical Engineering, Ho Chi Minh City University of Technology (HCMUT), Ho Chi Minh City, Vietnam. ORCID: https://orcid.org/0000-0002-5492-2313. E-mail: pminhtuan@hcmut.edu.vn

## Declare of Conflicting Interest

The author(s) declared no potential conflicts of interest with respect to the research, authorship, and/or publication of this article.

## Funding Statement

Hai Nhan Le is funded by Research Project Scholarship from The University of Queensland.

## Data Availibility

All data needed to evaluate the conclusions in the paper are present in the paper or in the Supplementary Materials.

## Author Contributions

H. N. Le: conceptualization, data curation, formal analysis, investigation, methodology, software, validation, writing - original draft. H. T. Nguyen: data curation, validation, writing - review & editing T. T. Nguyen: investigation, software, validation, writing review & editing. M. T. Pham: validation, writing - original draft, resources, supervision, project administration.

# Conceptual Design and Mathematical Modelling of a Novel 2-DOF Electromagnetic Actuator with Linear I/O Relationship

Electromagnetic actuators offer significant advantages for applications in high-precision engineering and fast-response robotic modules due to their frictionless operation, simple control by linear I/O relationship, compact components, and stability across different temperatures. However, extending the functionality of existing single degree-of-freedom (DOF) systems to create multi-DOF actuators often introduces complexities that negate the initial simplicity in control and mechanical design. To address this challenge, the conceptual design of a compact 2-DOF linear-rotary electromagnetic actuator characterized by linear transfer functions is introduced. The actuator stator incorporates a tubular Halbach array comprising five nonuniform NdFeB magnets, strategically arranged to generate simultaneous axial and radial magnetic fields that facilitate rotational and translational motions respectively. Furthermore, this research presents a semi-analytical method for determining actuator's output forces. This method integrates finite element analysis (FEA), utilizing magnetostatic simulation in ANSYS to account for the nonlinear behaviour of ferromagnetic material, with a mathematical model based on Lorentz force density along the copper wire within established magnetic fields. By employing this approach, generated electromagnetic forces corresponding to electrical currents can be determined without high-cost computing multiphysics FEA or intricate multidisciplinary mathematical models, while still able to clarify I/O relationships with force-torque constants of 3.72 N/A and 0.0072 Nm/A.

## INTRODUCTION:

### *2-DOF Electromagnetic Actuator*

Electromagnetic force has played a pivotal role in advancing the development of multiple degrees-of-freedom (DOF) actuators and high-precision systems [1, 2]. For 1-DOF applications, voice coil actuators (VCAs) [3], designed on the basis of closed magnetic circuit theory [4–6] and the Lorentz force law [7, 8], have enabled precise translational motion at the microscale and even the nanoscale. Building on the same electromagnetic principles, 2-DOF actuators have been developed with the capability to generate accurate linear–rotary displacements for automatic production lines [9, 10] and high-precision robotic modules [11–13]. Compared with traditional mechanical systems, as well as pneumatic, thermal, and piezoelectric actuators, electromagnetic actuators are generally more compact and demonstrate superior repeatability in high-speed operation. This advantage arises from their direct electromagnetic energy conversion, which avoids issues such as mechanical backlash in gear-based mechanisms, air compressibility in pneumatic systems, and thermal lag or hysteresis in thermal and piezoelectric actuators.

A wide variety of actuator designs have been reported in the literature. Tat [14, 15] introduced a model comprising a translational module with a dual-magnet (DM) configuration and a rotational module employing a circular Halbach array. Lei [16] and Spasoje [17] proposed designs featuring double copper-coil stators with a moving-magnet rotor, while Ping [18] and Kaikai [19, 20] developed novel movers incorporating permanent magnets with interlaced poles. In addition, a 2-DOF motor based on a magnetic screw structure [21] has shown considerable potential for future applications. Despite these advancements, current designs still present several challenges in practical implementation. These include the need for complex closed-loop control systems, stemming from the nonlinear relationship between input DC current and output electromagnetic force, as well as difficulties in manufacturing and assembly caused by the intricate configurations of permanent magnets [22].

To address these disadvantages, this paper proposes a linear–rotary electromagnetic actuator composed of two compact modules: a stator and a rotor. The stator is constructed using a 2D Halbach array [23, 24] formed by five neodymium ring magnets. Two soft-iron bases are placed at each end of the array to establish closed magnetic circuits for linear force generation, similar to the principle employed in voice coil actuators (VCAs) [25, 26]. In addition, the central region of the magnet array generates axial magnetic flux, which is utilized for torque production. Guided by the orientation of the stator’s magnetic fields, the rotor is designed with two distinct copper coils to produce the corresponding electromagnetic forces. The operation of both coils follows the Lorentz force law (or equivalently the right-hand rule), which ensures a linear relationship between the input DC current and the resulting electromagnetic forces. This inherent linearity eliminates the need for complex closed-loop control systems previously required, enabling the proposed actuator to be effectively applied in short-stroke applications using a simple linear open-loop control strategy.

### ***Method for Calculating Electromagnetic Forces in Complex Magnetic Fields***

Furthermore, a mathematical model is developed in this paper to determine the maximum output force–torque and the input/output (I/O) relationship for controlling the 2-DOF actuator, derived from the fundamental Lorentz force equation. However, due to the complex distribution of magnetic flux within the nonuniform Halbach array, the finite element method (FEM) [27–29] is employed through magnetostatic simulations in ANSYS to predict the actuator’s axial and radial magnetic flux densities. To ensure high accuracy, nonlinear B–H curves [30, 31] of N52 neodymium and M2 steel, used as the ferromagnetic materials for the magnets and the soft-iron bases at both ends, are incorporated into the simulation, while the remaining materials are modelled with linear magnetic characteristics.

The remaining of the paper is organized as follow: the electromagnetic actuator design, mathematical model and magnetostatic analysis of the proposed design are mentioned in the Materials and Methods section, results of the magnetostatic analysis and output force-torque are presented in Results section.

## **MATERIALS AND METHODS:**

### ***Electromagnetic Actuator Design***

The actuator principle is developed based on the Lorentz force for a wire with electrical current placed in an external magnetic field, which can be stated that the force density $\mathrm{d}\vec{F}$ (per unit of length) along the wire length $L$ is also the cross product of electrical current and magnetic flux density vectors as illustrated in Figure 1. To achieve the desired output force density along the wire, the orientation of magnetic fields is controlled by the stator configuration with N52 permanent magnets, while the rotor will determine the electrical current direction.

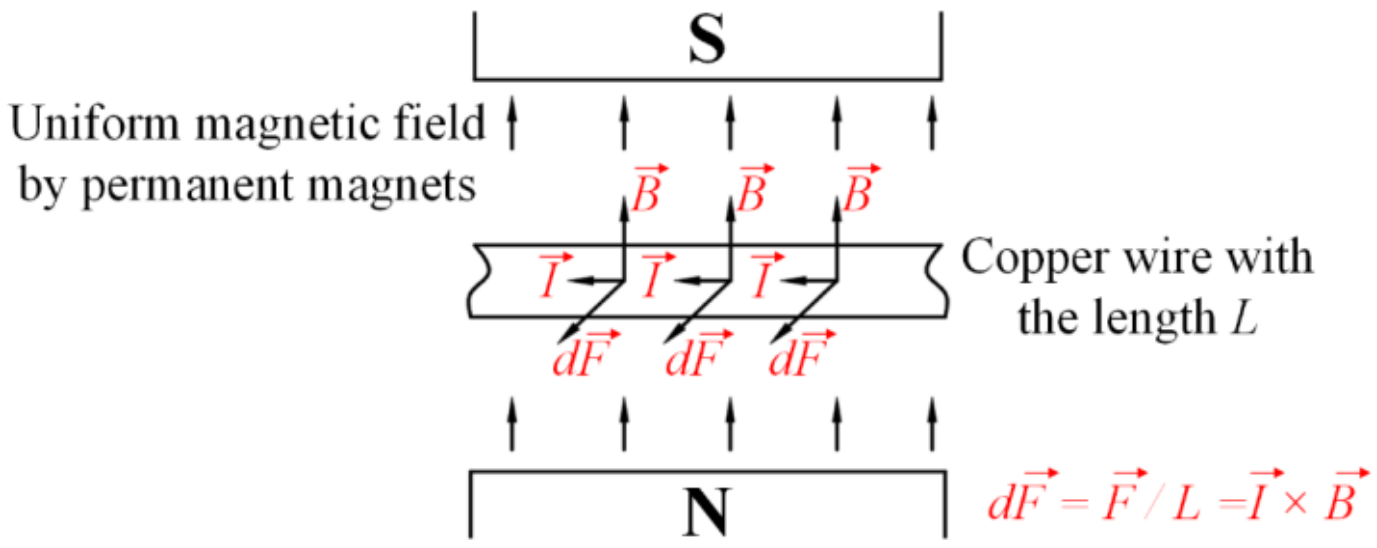

Figure 1. Expression in vector form for the electromagnetic force density along the copper wire length. A system actuated by electromagnetic force $\vec{F}$ can be manipulated by two basic factors, i.e. electrical field can be presented by $\vec{I}$ and magnetic field $\vec{B}$. Electromagnetic force $\vec{F}$ can be considered as a field along the wire length $L$ with density $\mathrm{d}\vec{F}$ at a single point.

### *Stator Configuration*

To obtain the magnetic fields with both axial and radial orientations, a linear Halbach array is applied as shown in Figure 2a. Here, there are four important regions inside the stator that contain desired magnetic flux densities. While regions I-II provide highly axial magnetic fields for the circular electromagnetic force to produce output torque, the radial magnetic flux $\Phi$ in air regions III-IV of closed magnetic circuits is used for linear force generation.

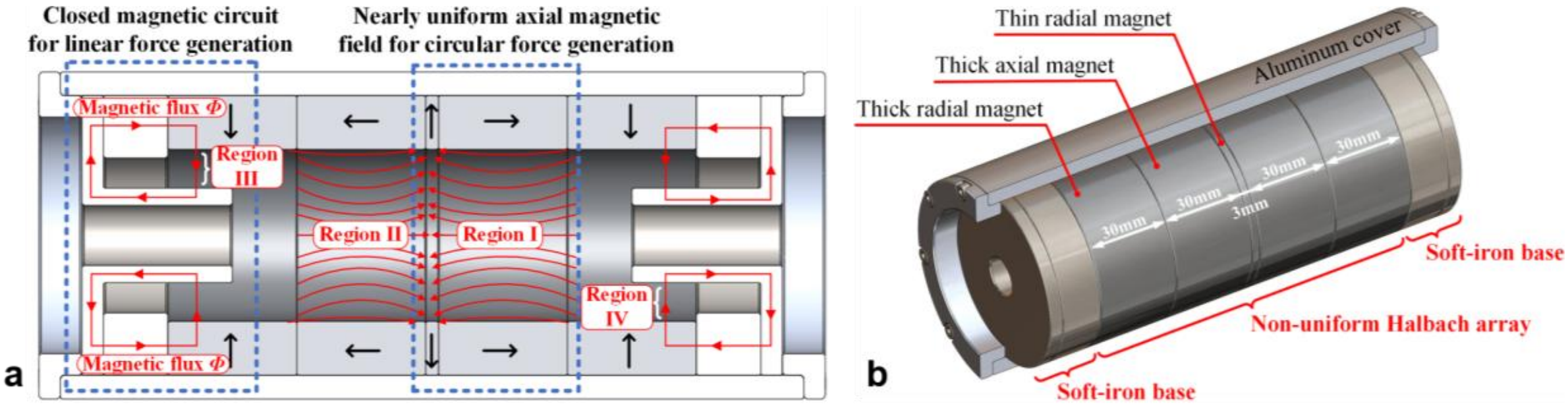

Figure 2. Conceptual design of the actuator stator. Magnetic fields inside the Halbach array (a). Components of the single tubular stator for the linear-rotary actuator with nonuniform Halbach array (b).

Based on the concept of the 2D Halbach array, a tubular stator is developed with compact components as illustrated in Figure 2b. Boundary dimensions of the actuator are restricted by the outside diameter ($OD$) Ø75 mm and the axial length ($AL$) 190 mm ($OD$ is constrained to fit a compliant mechanism as a force sensor, while $AL$ is the length to enclose all thicknesses of permanent magnets and soft-iron components). Instead of using permanent magnets with the same thickness as previous Halbach array models [32, 33]; only sided magnets have 30 mm thickness because they directly provide desired magnetic fields I-II-III-IV. The centre magnet has its thickness minimized to 3 mm, which is also the minimum size recommended by the manufacturer, because its radial magnetic flux could create another circular electromagnetic force that eliminates the desired torque produced by regions I-II. This drawback by the centre magnet will be demonstrated and analysed specifically in the mathematical model of rotational section later.

At each end of the Halbach array, a M2 steel base (with high percentage of iron, this can be considered as soft-iron material transferring the magnetic flux) is assembled to construct the magnetic circuit and the stator module is covered by a 6061T6 aluminium alloy layer outside to prevent magnetic attraction.

### *Rotor Configuration*

Based on the orientation of the magnetic field regions within the stator, the rotor is designed with two distinct copper-coil sections: a translational coil and a rotational coil, as illustrated in Figure 3. Both coils are mounted on a single output shaft, which can be assembled with conventional mechanisms or commercial bearings (e.g., ball bearings, linear bearings) for low- to medium-precision applications. For high-precision applications, the actuator shaft can be integrated with compliant mechanisms [34–36] to achieve output displacements at the micro- or even nanoscale. In this case, the transfer functions remain highly linear, owing to the elastic deformation governed by Hooke’s law.

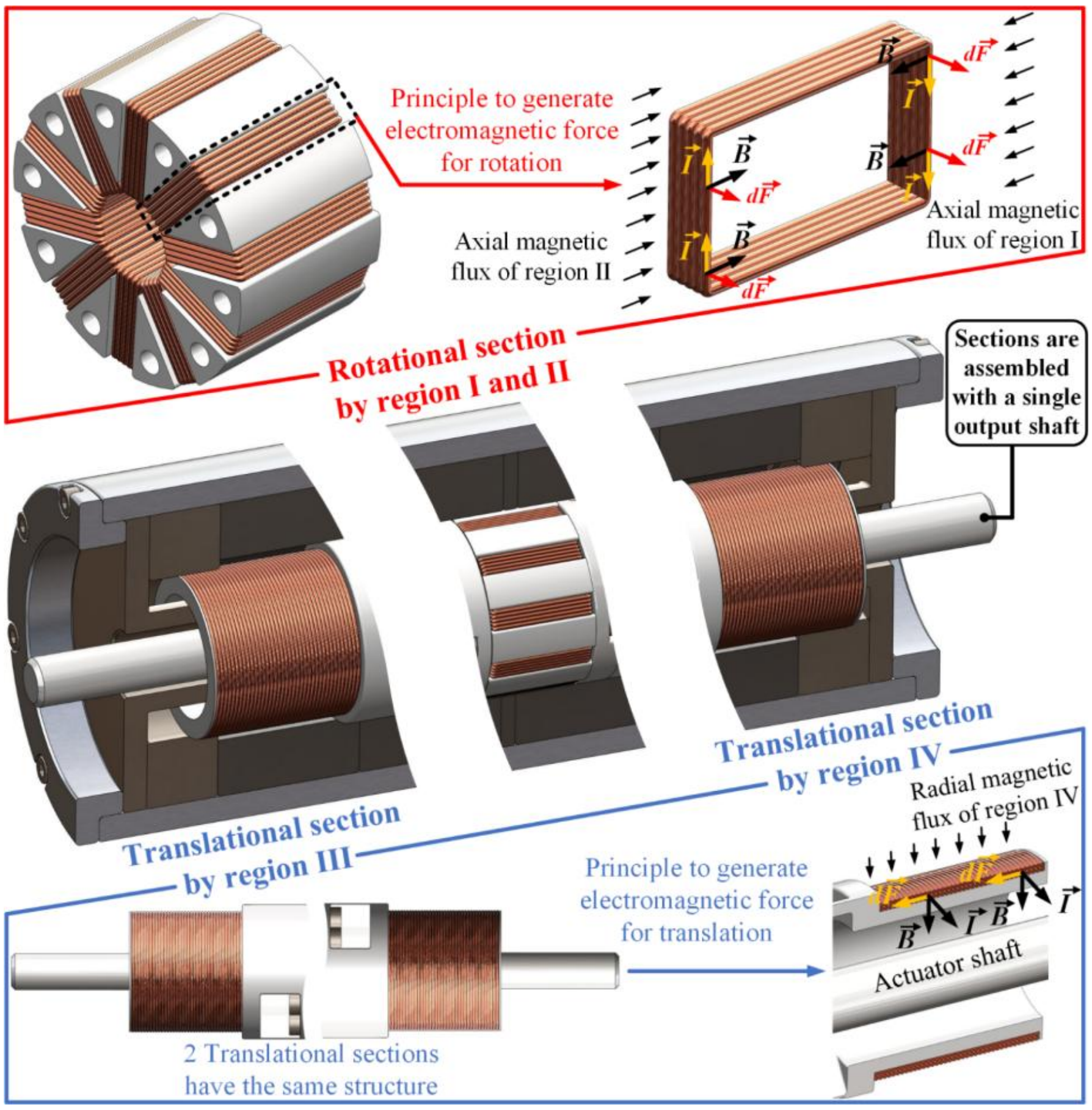

Figure 3. Electromagnetic force concepts of the actuator rotor. The principle of circular electromagnetic forces for rotational motion is demonstrated in the upper section (red box) while electromagnetic force for translational motion with the similar principle to VCAs is presented in the lower section (blue box).

For the rotational section, the coil is designed with ten slots for winding. Each slot contains multiple turns of wire, with the two sides of every turn positioned in different magnetic field regions (I–II), as illustrated in Figure 3. Each slot therefore generates a circular force tangential to the coil radius, and the combined electromagnetic forces from all ten slots produce the total torque.

For the translational section, the symmetrical configuration of the Halbach array is exploited by employing two cylindrical coils placed at opposite ends, designed in a manner similar to the VCA model. Subjected to the radial magnetic flux in regions III–IV, these coils generate a linear electromagnetic force that drives the output shaft. The detailed force analysis will be presented in subsequent sections.

## ***Mathematical Modelling***

The linear and rotary motions of the actuator operate independently, as shown in Figure 4a. Accordingly, the translational and rotational sections are analysed separately using the Lorentz force equation. The objective of this mathematical model is to determine the maximum force and torque generated by the actuator, as well as to establish the linear relationship between the input DC current and the output electromagnetic force–torque for control purposes.

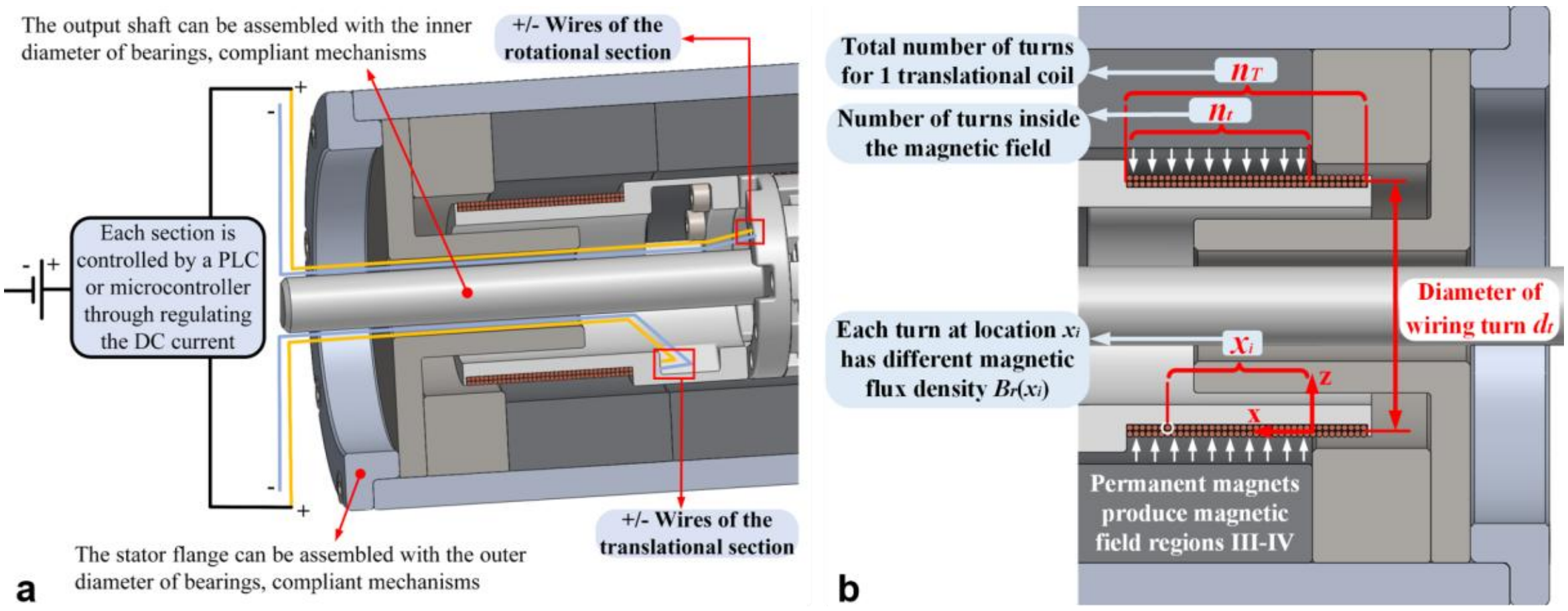

Figure 4. Parameterization of the translational section. General diagram for power supply, motion guidance, and controller modules of the 2-DOF actuator (a). Parameters for the analysis of the translational section in radial magnetic region III or IV (b).

### *Translational Section*

Because the translational section consists of two symmetrical copper coils, the result for both can be obtained by doubling parameters of one-sided coil. From Figure 4b, the length of copper wire which locates inside the radial magnetic fields III-IV is determined by considering the number of wiring turns and perimeter of each turn. The total wire length of two coils $L_T$ can also be estimated for later calculation when substituting $n_t$ by the total number of turns for one sided coil $n_T$. The maximum linear force of the proposed design depends mostly on the highest DC current that translational coils can tolerate before melted by the Joule heating. Thus, this limit current value can be identified by the Joule’s heating formula. Furthermore, the total electrical resistance of the translational section is calculated based on the resistivity of copper.

When working with discrete and fast cycles (input signals are short pulses of DC current), the Joule heat can be assumed to completely convert into the energy that raises the copper wire temperature without conduction, convection or radiation following specific heat formula, which can be stated that $Q_t$ is equal to the energy for the wire to increase its initial temperature ($T_1$ = 20 ºC for room temperature) up to the maximum temperature of wire insulation ($T_2$ = 100 ºC). For maintaining a continuous force, the mentioned Joule heat will be diffused by heat transfer to the surrounding environment; hence, the copper wire cannot be melted for any current value below $I_t$ with an operating duration shorter than $t$. Two parameters $I_t$ and $t$ are mutually dependent, and the value of $t$ will be constrained to estimate the peak current. By this method, the maximum input DC current can be determined rapidly and still guarantee that the actuator will not fail in both working cases: instantaneous peak force and continuous force.

Based on the value of $I_t$, the maximum force and the force value for every input DC current $I$ can be acquired by Equation (1) if the radial magnetic flux density in region III or IV is identified. The Equation (1) is built by considering the electromagnetic force generated by a wiring turn with corresponding magnetic flux density $B_r(x_i)$ inside regions III-IV shown in Figure 4b.

$$F_t = 2\pi \, d_t I \sum_{i=1}^{n_t} B_r(x_i) \tag{1}$$

where $F_t$ is the linear force generated by the translational section with two coils, $B_r(x_i)$ is the radial flux density at $x_i$ along $L_t$ for each wiring turn inside region III or IV.

### *Rotational Section*

The method to estimate the maximum allowable current $I_r$ for the rotational coil is similar to $I_t$ . Thus, the circular electromagnetic force to create output torque can be determined if the axial magnetic flux density is identified. The integral Equation (2) to calculate the electromagnetic force $F$ for every wire at one side in Figure 5a can be achieved when considering the force density along the length of one wire. Then, to compute the desired torque of rotational section $T_i$, the total circular force of wiring turns (each turn consists of 2 wires in two different magnetic fields I-II) will be multiplied to the corresponding radius value as expressed in Equation (3).

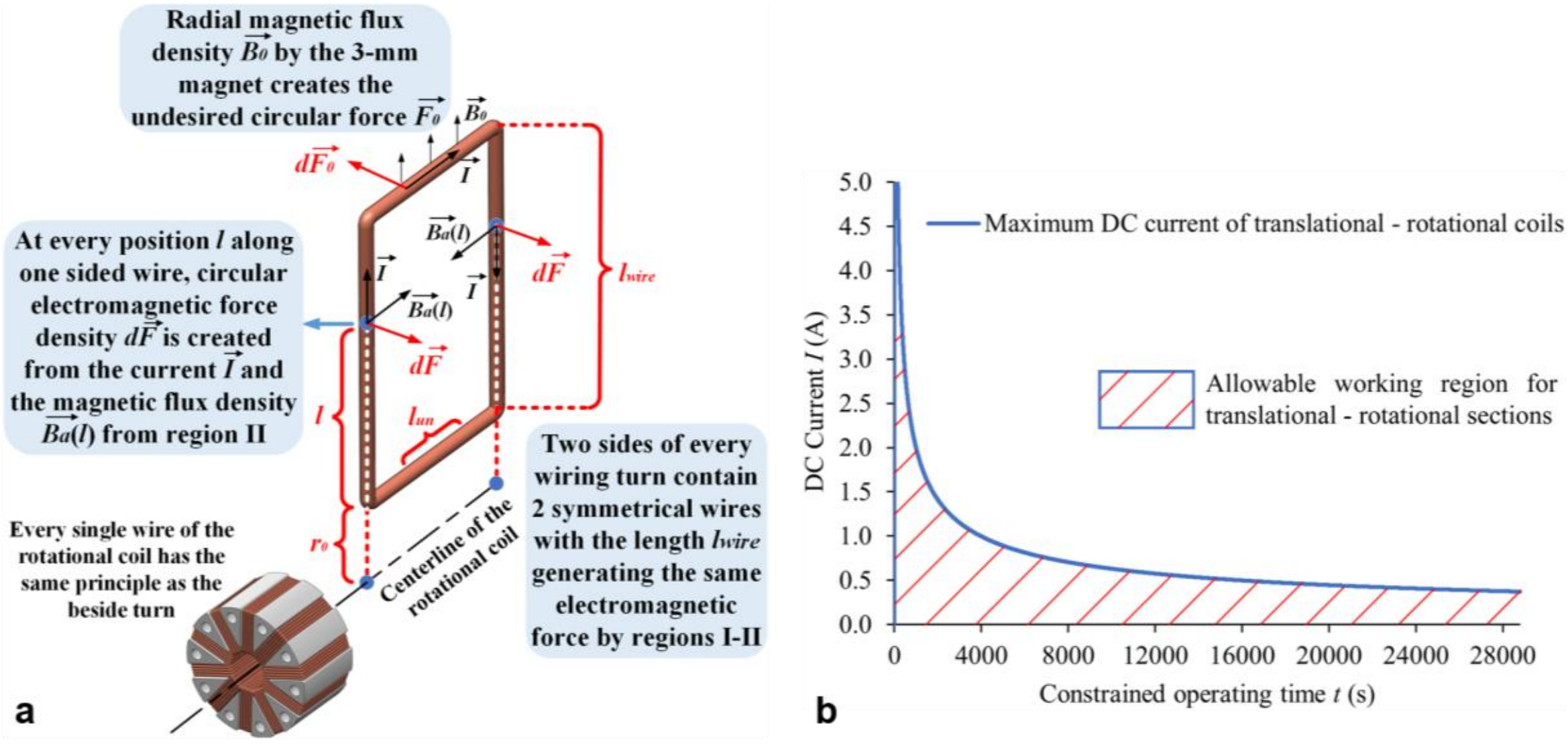

Figure 5. Parameterization of the rotational section. Circular forces generated by every single wiring turn of the rotational coil to create the output torque (a). Allowable input DC current regions with corresponding operating duration for the actuator (b).

$$F = I \int_0^{l_{wire}} B_a(l) \mathrm{d}l \tag{2}$$

$$T_i = 2n_r \, I \int_0^{l_{wire}} B_a(l)(r_0 + l) \, \mathrm{d}l \tag{3}$$

where $F$ and $T_i$ are the desired electromagnetic force-torque, $B_a(l)$ is the axial magnetic flux density at the position with length $l$, $l_{wire}$ is the length of a single vertical wire in Figure 5a, $n_r$ is the total number of wiring turns for rotational coil and $r_0$ is the inner radius of this coil.

Furthermore, the radial magnetic field from the 3-mm magnet can also create a circular electromagnetic force to eliminate the desired torque $T_i$; therefore, the force of every wire locating in this radial field $F_0$ and the corresponding torque $T_0$ by all of copper wires are estimated by Equation (4) and Equation (5) respectively, which are also derived based on the force density $\mathrm{d}F_0$ along the horizontal length $l_{un}$ inside undesired field from Figure 5a, and then subtracted by the above desired torque $T_i$ to obtain final output torque $T$ as demonstrated in Equation (6).

$$F_0 = IB_0l_{un} \tag{4}$$

$$T_0 = n_r F_0(r_0 + l_{wire}) \tag{5}$$

where $F_0$ and $T_0$ are the undesired electromagnetic force-torque, $B_0$ is the radial magnetic flux density at central position by the 3-mm magnet, $l_{un}$ is the length of a single horizontal wire in Figure 5a. The value $B_0$ along the length of each horizontal wire can be considered as uniform because of the short length of the central magnet and close distance between this magnet and horizontal copper wires.

$$T = n_r I \left[ 2 \int_0^{l_{wire}} B_a(l)(r_0 + l)\mathrm{d}l - B_0l_{un}(r_0 + l_{wire}) \right] \tag{6}$$

The above mathematical models for translational and rotational sections require constants and designed dimensions to be conducted; these values are summarized then in Appendix Table A1. The values of maximum current for translational and rotational sections are evaluated based on the required operating time following allowable regions in Figure 5b.

### ***Magnetostatic Analysis by Finite Element Method***

To calculate the radial magnetic flux density of the translational section in region III or IV, each end of the stator can be considered as an equivalent magnetic circuit as shown in Figure 6a and solved by Hopkinson’s law [37, 38]. However, the magnetic circuit method will assume that regions III-IV are axially uniform magnetic fields along the magnet thickness, while these regions contain the magnetic flux with sinusoidal pattern produced by the Halbach array.

The axial magnetic flux density of the rotational section can be determined from the analytical approach described by the Fourier serries [39, 40] as demonstrated in Figure 6b; but due to the nonuniform thicknesses of permanent magnets, this method can also lead to high error. From the limitation of analytical methods, FEM would be employed to predict magnetic flux densities and then substituted into Equation (1) and Equation (6) to achieve the electromagnetic force-torque of the actuator.

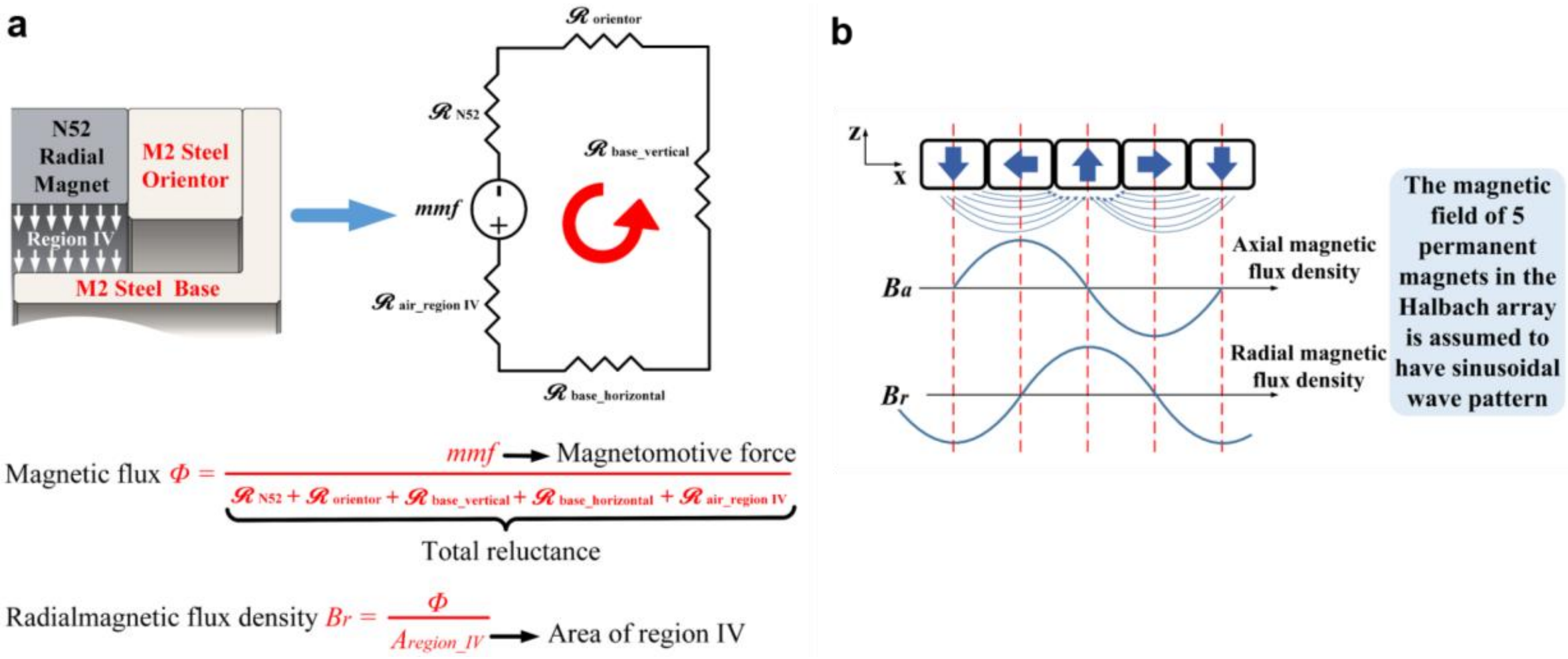

Figure 6. Calculus-based models for solving practical magnetic fields. Equivalent magnetic circuit with magnetomotive force from the thick radial magnet and magnetic reluctances by material layers of the translational section (a). Fundamental harmonic model of the linear Halbach array for rotational section (b) based on Fourier series.

## *FEM Modelling*

The ANSYS model consists of four main components, as illustrated in Figure 7. In addition to the mechanical parts shown in Figure 2, a spherical solid is included to represent the external air surrounding the tubular stator. The permanent magnets are modelled using hexahedral elements, as they are treated as hard-iron materials in which the magnetic field lines are extremely dense. The remaining components are meshed with tetrahedral elements to more effectively accommodate the complex stator geometry.

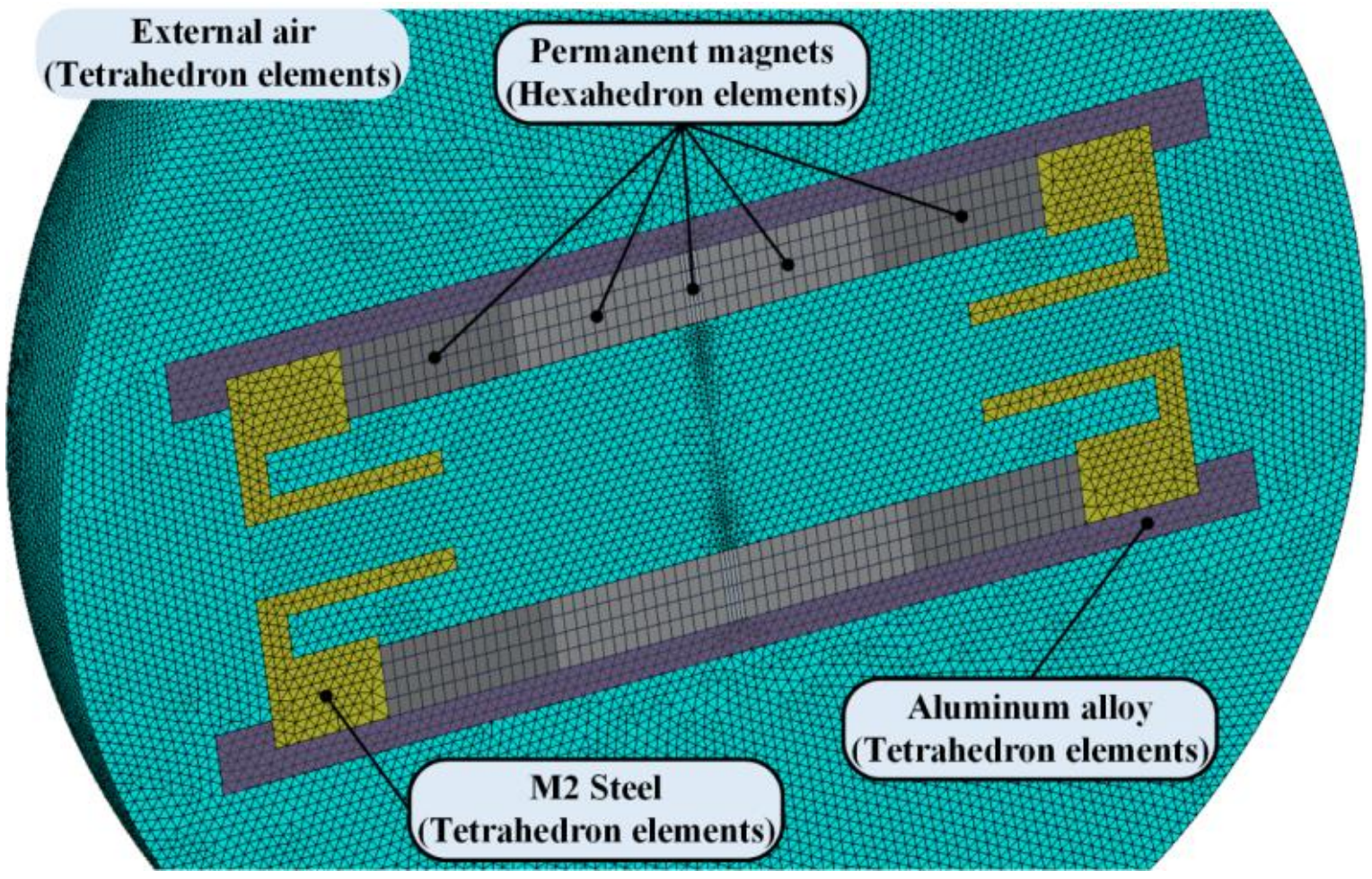

Figure 7. FEM modelling in ANSYS with two types of meshing element: hexahedron and tetrahedron.

### *Material Definition*

For the aluminium alloy of the cover and external air, they are assumed to be paramagnetic and have linear magnetic characteristic (their permeabilities are equal to the permeability of free space $\mu_0 = 4\pi \times 10^{-7}$ H/m). M2 steel with low carbon composition and N52 neodymium are ferromagnetic [41-43]; therefore, it is crucial to analyse their nonlinear permeabilities demonstrated by B-H curves in Figure 8.

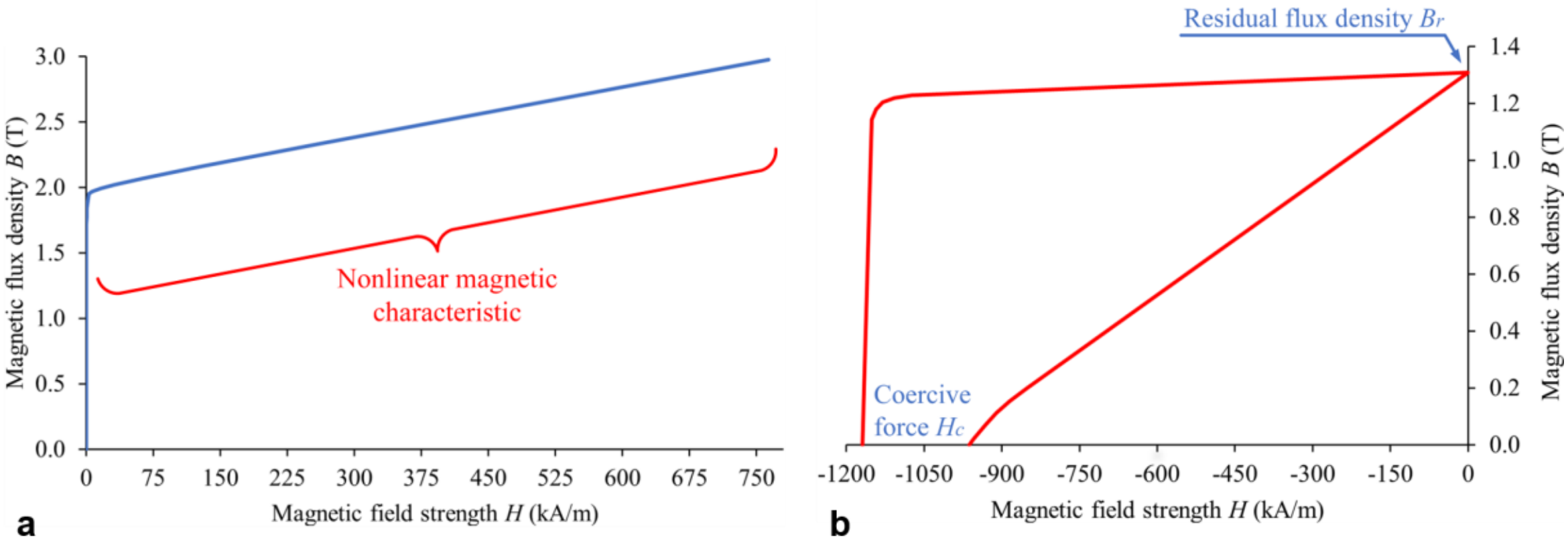

Figure 8. Nonlinear B-H curves for M2 steel (a) and N52 neodymium (b) at 20ºC in finite element analysis (FEA).

Additionally, N52 neodymium can be considered as a hard magnetic material with constant coercive force and residual flux (magnets are magnetized by the magnetic intensity of manufacturer electromagnet and then this intensity is 0 when the magnetization is over). By this way, the computing power and analysing time for the simulation are reduced due to the suppression of the N52 B-H data. To summarize the FEM material definition, the setup is listed in Appendix Table A2.

## RESULTS AND DISCUSSION:

### *Magnetic Flux Density*

From FEA, the magnetic fields inside the stator are demonstrated in Figure 9a. It is obvious that the orientation of four desired regions show a correct tendency as expected in Figure 2. Axial and radial flux densities shown in Figures 9b and 9c respectively also imply the effectiveness of the tubular Halbach array when it is capable of providing strong axial fields along lengths of regions I-II and strong radial fields within regions III-IV. Nevertheless, the stator design also shows a drawback which is the highly radial magnetic flux at central position (this field will create a circular force and reduce the desired output torque).

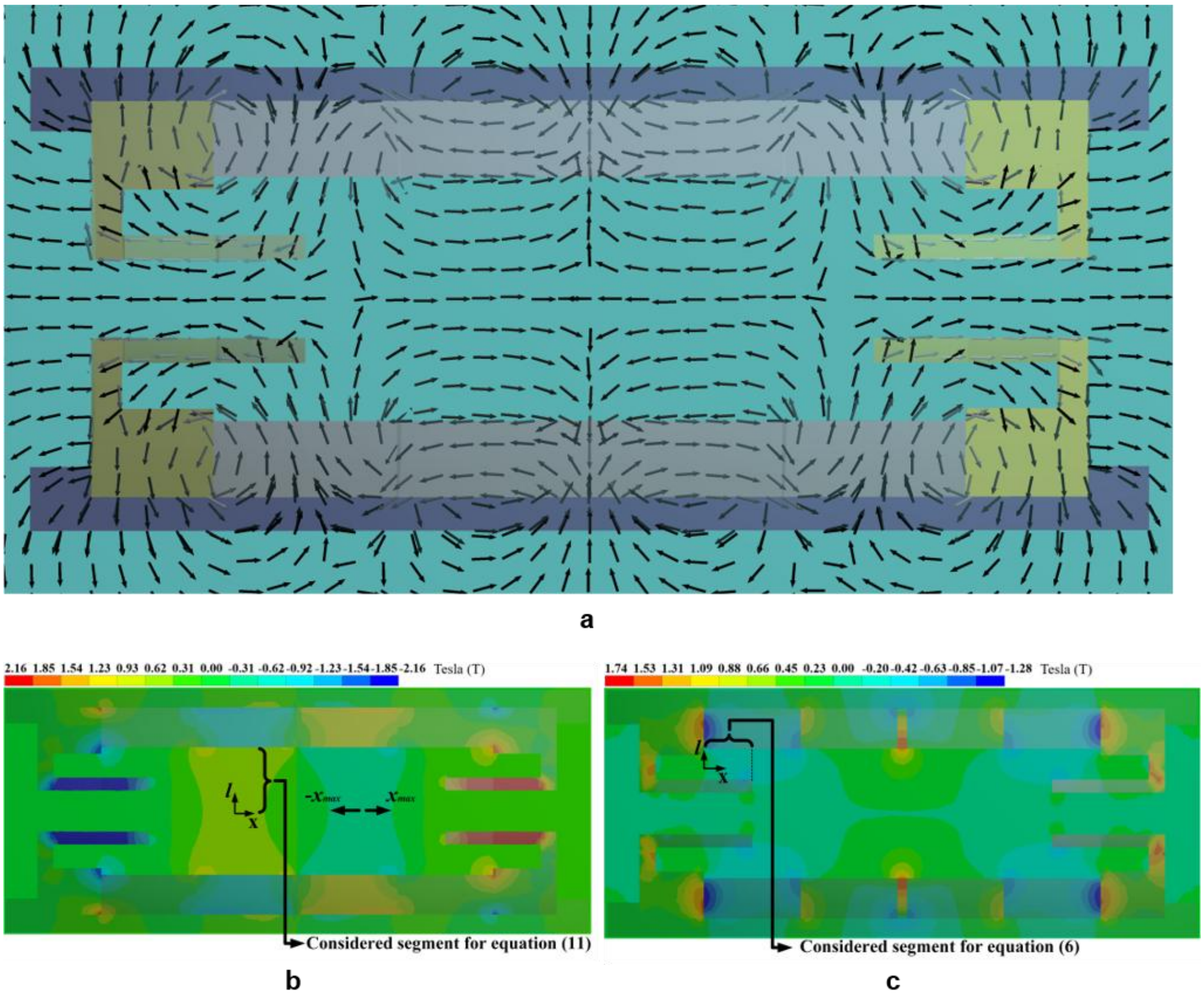

Figure 9. Distribution and orientation of magnetic field inside the actuator stator. FEM results for magnetic field lines (a), axial magnetic flux density (b) and radial magnetic

flux density (c) inside the single tubular stator. Non-linear B-H curves for M2 steel (a) and N52 neodymium (b) at 20ºC in finite element analysis (FEA).

From the FEM result for axial and radial magnetic flux densities, values of $B_r$ and $B_a$ for copper-wire turns locating inside regions I-II-III-IV can be determined and expressed in Figures 10a and 10b beside results achieved from analytical approaches. Comparing to the tendency of magnetic fields from FEM, analytical models (harmonic model for axial fields and magnetic circuit for radial fields) show distinct difference to the magnetic behaviour of the actual stator achieved from FEA as presented in Figure 10. From the distribution of magnetic fields, the displacement limit for both sections of the electromagnetic actuator can be derived. This is the axial range $x_{max}$ in Figure 9b that translational and rotational coils must be located in to be continuously influenced by magnetic regions I-II-III-IV, which is more than 7 mm for forward translation.

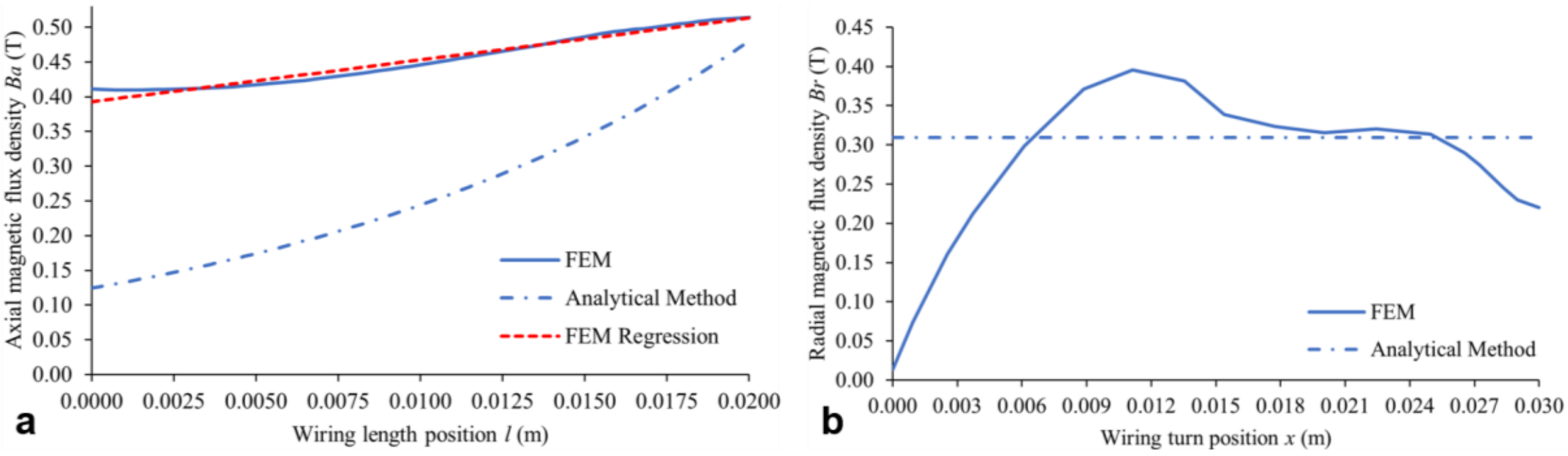

Figure 10. Distribution of magnetic flux along wiring direction. FEM result for the axial magnetic flux density along l in region I or II (a) and radial magnetic flux density along x in region III or IV (b).

The large discrepancy between FEM and analytical approach arises from the limitations of the analytical method (Figure 10), which employs a magnetic scalar potential approach combined with Fourier transforms (Figure 6). Our study proposes a mathematical model integrating both analytical and numerical methods to simplify the calculation of electromagnetic forces, benefiting both academic researchers and industrial engineers. This approach was chosen for two main reasons: (1) solving the problem purely analytically would require complex multidisciplinary mathematical models, while purely numerical methods would demand high-performance multiphysics simulations; and (2) existing analytical models for Halbach arrays are primarily suited for uniform magnet configurations, whereas our design employs a non-uniform arrangement. Consequently, the analytical results show significant deviations compared to FEM results, reflecting the limitations of analytical modelling for non-uniform Halbach arrays and justifying the use of FEM for calculating actuator output force and torque. Furthermore, presenting both FEM and analytical results highlights the superior capability of non-uniform Halbach arrays to effectively redirect magnetic field orientations for targeted applications.

Because magnetic flux densities along lengths of regions I-II have high linearity, $B_a$ can be considered as a linear function in Equation (7) of $l$. Then, $B_a(l)$ is identified by the linear regression [44] and illustrated in Figure 10a.

$$B_a(l) = 6.0363l + 0.4237 \tag{7}$$

### ***Linear Transfer Functions***

By the substitution of values $B_r(x_i)$ and Equation (7) into Equations (1) and (6) respectively, linear transfer functions in Equations (8) and (9) between the input DC current and the output electromagnetic force-torque can be determined; and based on determined values for the maximum allowable current of each section $I_t$ and $I_r$, the highest continuous force-torque produced by the actuator can be also obtained and summarized in Table 1.

$$F_t = 3.7191 \times I \tag{8}$$

$$T = 0.0072 \times I \tag{9}$$

Table 1. Results based on the Mathematical Model Integrating Finite Element Analysis

| Parameter | Translational Section | Rotational Section | Unit |
| --- | --- | --- | --- |
| Heat energy from 20 to 100ºC | $Q_t = 2093.17$ | $Q_r = 1232.31$ | J |
| Electrical resistance | $R_t = 0.5163$ | $R_r = 0.3045$ | Ω |
| Force constant | 3.7191 | - | N/A |
| Torque constant | - | 0.0072 | Nm/A |
| Maximum instantaneous force-torque for testing ($t = 10$ s) | $F_t = 74.38$ | $T = 0.1433$ | N - Nm |
| Maximum continuous force-torque for testing ($t = 3600$ s) | $F_t = 3.94$ | $T = 0.0076$ | N - Nm |
| Maximum translation | 7 | 7 | mm |
| Maximum rotation | Depending on the guidance system | Depending on the guidance system | degree |

In addition, for the sinusoidal wave pattern of the magnetic field inside the stator, axial magnetic regions I-II can contain the radial flux component while radial regions III-IV can include the axial flux component as shown in Figures 9b and 9c; this behaviour can lead to the generation of undesired electromagnetic forces that affect the function of translational and rotational sections. However, due to the symmetrical concept of both coils, these forces can be eliminated by them-selves. For the axial magnetic flux affecting translational coils, opposite force pairs will be created and cancel each other as demonstrated in Figure 11a.

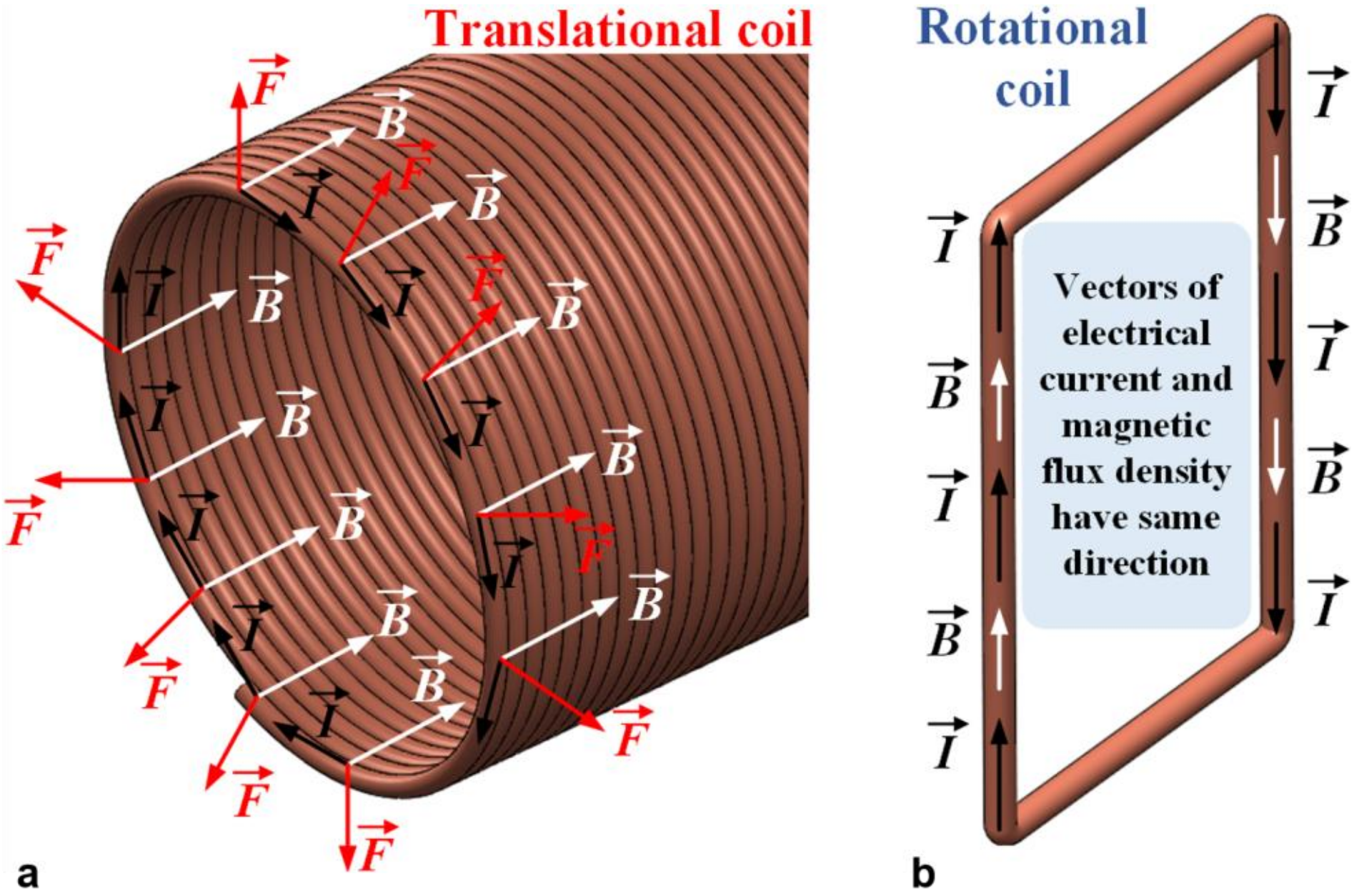

Figure 11. Self-Elimination of undesired force components. Undesired electromagnetic forces generated by the axial magnetic flux in regions III-IV (a) and by the radial magnetic flux in regions I-II (b).

For the radial magnetic flux affecting on the rotational coil, because radial field lines align on the same direction as copper wire turns, which is also the direction of the electrical current $I$ as presented in Figure 11b, and the cross-product relationship between three parameters from Eq. (1), the rotational coil will generate no electromagnetic force by the undesired radial flux component.

### ***Stator Prototyping with Low-Cost Characteristic***

According to the information provided by the magnet manufacturer, it is technically feasible to fabricate a circular NdFeB52 magnet with radial magnetization. However, the manufacturer also indicated that this approach would be associated with a considerably high production cost, as it requires a customized fixture to securely hold the magnet during the magnetization process using electromagnets. To overcome this limitation, we introduced an alternative design in which the single circular magnet ring is divided into two semicircular segments (Figure 12). This modification greatly simplifies the fabrication process and significantly reduces cost. Furthermore, simulation analyses confirmed that employing semicircular magnets does not alter the magnetic field distribution within the stator, thereby demonstrating that the proposed configuration maintains the intended electromagnetic performance while improving manufacturability and cost efficiency.

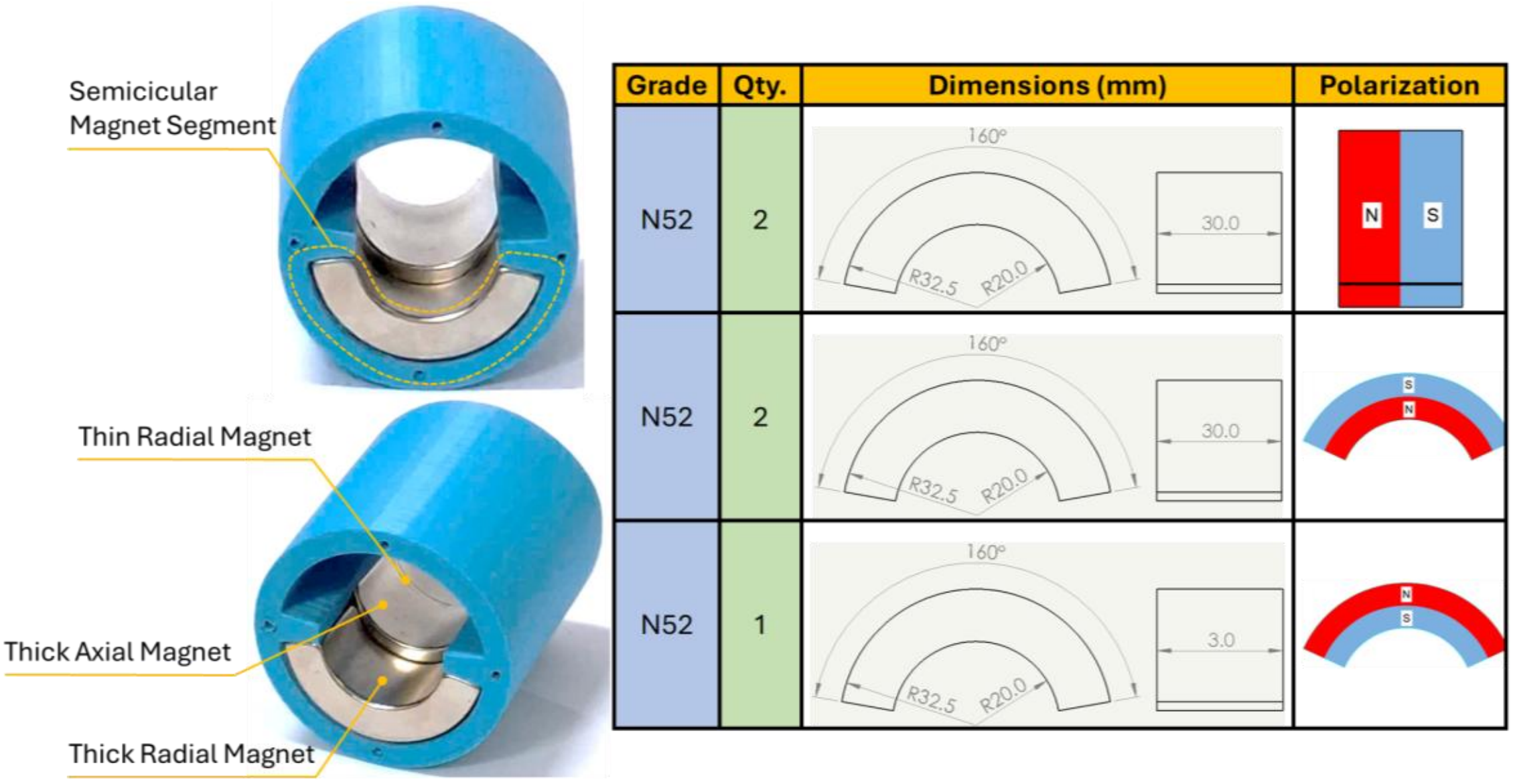

| Grade | Qty. | Dimensions (mm) | Polarization |
| --- | --- | --- | --- |
| N52 | 2 | 160° R32.5 R20.0 30.0 | N S |
| N52 | 2 | 160° R32.5 R20.0 30.0 | S N |
| N52 | 1 | 160° R32.5 R20.0 3.0 | N S |

Figure 12. Proposed solution for a cost-effective magnet configuration. Two Halbach arrays with a semicircular structure were fabricated for the actuator stator to replace the single-ring design (left). Detailed information on the magnet layers is provided (right) to guide the actual fabrication process.

### ***Application Prospects of the Proposed Actuator***

For practical applications, the proposed 2-DOF low-stroke actuator, characterized by linear input/output and frictionless motion, offers significant advantages in domains where high precision, smooth operation, and minimal mechanical wear are essential. In precision positioning systems, such actuators can be employed for the fine alignment of optical components in laser systems, microscopes, and telescopes, as well as in semiconductor manufacturing processes such as wafer handling and lithography, where even sub-micron deviations can adversely affect performance. In biomedical engineering, their ability to deliver ultra-precise and smooth motion makes them well-suited for microsurgical instruments, where both patient safety and treatment efficacy depend on reliable actuation. Beyond these domains, the actuator can also serve in research and experimental platforms, such as magnetic levitation systems and advanced mechatronic test rigs, where frictionless motion enables the investigation of true dynamic responses without parasitic losses. Collectively, these features highlight the strong potential of the proposed actuator for industries in which precision, reliability, and efficiency are critical.

## CONCLUSIONS:

From acquired linear transfer functions of the 2-DOF actuator, the proposed design shows potential applications in high-precision and fast-response systems with open-loop control and linear transfer functions, which can reduce the signal linearization burden and suppress the requirement of closed-loop sensors. With compact dimensions ∅75 mm x 180 mm and can be still miniaturized, this linear-rotary actuator is capable of being integrated into current industrial production lines, control valves for fluid systems, modular robotic components, or even actuating apparatus for the space technology with lubrication-free and high-repeatability features. For the future, the output electromagnetic force-torque of the actuator can be improved by increasing the number of wiring turns, changing the soft-iron material with greater magnetic conductivity (lower permeability), and prolonging the length of re-quired N52 permanent magnets, etc.

Moreover, by combining both finite element method to predict the magnetic flux density and analytical approach based on the Lorentz force density along the wire length in an external magnetic field, the semi-analytical method serving for rapid electromagnetic force calculation is achieved from this paper with potential applications in the future development of electromagnetic actuators and motors, which can contain complex wiring configuration.

Further research for the thermal aspect of the actuator especially for the maximum DC current with conduction - convection - radiation consideration and the effect to soft-iron materials by the varying temperature should be also conducted to explore the actuator function in high-temperature and long-cycle conditions.

## Acknowledgements

We acknowledge Ho Chi Minh City University of Technology (HCMUT), VNU-HCM and The University of Queensland (UQ) for supporting this study.

## Ethical Considerations

This article does not contain any studies with human or animal participants.

## Appendix

Table A1. Constants and Dimensions for Mathematical Model of the 2-DOF Actuator

| Symbol | Description | Value | Unit |
| --- | --- | --- | --- |
| Constants | | | |
| $\rho_{Cu}$ | Electrical resistivity of copper | $1.72 \times 10^{-8}$ | $\Omega$m |
| $\rho$ | Mass density of copper | 8960 | $kg/m^3$ |
| $C_{Cu}$ | Specific heat of copper | 385 | J/kg ºC |
| $T_1$ | Room temperature | 20 | ºC |
| $T_2$ | Maximum temperature of copper wire insulation | 100 | ºC |
| Translational Section Dimensions | | | |
| $n_t$ | Number of the wiring turns inside region III or IV | 58 | turns |
| $n_T$ | Total number of the wiring turns for one-sided coil | 76 | turns |
| $d_t$ | Diameter of every wiring turn | 0.0316 | m |
| $d_{wire}$ | Diameter of the copper wire | 0.0008 | m |
| $L_t$ | Wiring length for $2n_t$ turns | 11.51 | m |
| $L_T$ | Wiring length for $2n_T$ turns | 15.09 | m |
| $m_{wire}$ | Wire mass for $2n_T$ turns | 0.068 | kg |
| Rotational Section Dimensions | | | |
| $n_r$ | Total number of wiring turns | 100 | turns |
| $l_{wire}$ | Length of the vertical wire for each wiring turn | 0.0115 | m |
| $l_{un}$ | Length of the horizontal wire for each wiring turn | 0.0030 | m |
| $r_0$ | Inner radius between the coil center and wiring turns | 0.0052 | m |

Table A2. Summary of the Material Definition for Magnetostatic Analysis in Ansys

| **Material** | | **Element type** | **Definition data** | **Data source** |
| --- | --- | --- | --- | --- |
| Ferromagnetic | N52 | Hex | B-H curve (20 ºC) or coercive force-residual flux | Xiamen Balin New Materials Co., Ltd |
| | M2 | | B-H curve (20 ºC) | |
| Paramagnetic | 6061T6 | Tetra | $\mu_0 = 4\pi \times 10^{-7}$ | Granta materials data |